\documentclass[letterpaper]{article} 
\usepackage{aaai2027}  

\usepackage[hyphens]{url}  
\usepackage{graphicx} 
\usepackage{subcaption}
\usepackage{natbib}  
\usepackage{caption} 
\usepackage{amsmath}
\usepackage{float}
\usepackage{booktabs}
\usepackage{array}
\usepackage{multirow}
\usepackage{placeins}
\usepackage{algorithm}
\usepackage{algorithmic}

\usepackage{newfloat}
\usepackage{listings}
\usepackage{booktabs}
\usepackage{multirow}
\usepackage{makecell}
\usepackage{xcolor}
\usepackage{amsthm}
\usepackage{amsmath}
\usepackage{amssymb}

\usepackage[table]{xcolor}
\definecolor{oursrow}{gray}{0.94}
\usepackage{tabularx}

\usepackage{array}
\usepackage{cleveref}
\newcounter{insight}
\crefname{insight}{Insight}{Insights}
\Crefname{insight}{Insight}{Insights}
\newcolumntype{Y}{>{\centering\arraybackslash}X}

\DeclareCaptionStyle{ruled}{labelfont=normalfont,labelsep=colon,strut=off} 
\floatstyle{ruled}
\newfloat{listing}{tb}{lst}{}
\floatname{listing}{Listing}

\usepackage{booktabs}

\title{Trajectory-Aware Universal Adversarial Attack against Query-Based Multi-Object Tracking}

\author{
    Yifan Hu\textsuperscript{\rm 1,2},
    Ziqi Zhou\textsuperscript{\rm 2,3},
    Lulu Xue\textsuperscript{\rm 1}\thanks{Lulu Xue is the corresponding author.},
    Yufei Song\textsuperscript{\rm 1},
    Junbi Zhang\textsuperscript{\rm 1},
    Minghui Li\textsuperscript{\rm 4},\\
    Shengshan Hu\textsuperscript{\rm 1},
    Leo Yu Zhang\textsuperscript{\rm 5}
}

\affiliations{
 \textsuperscript{\rm 1} School of Cyber Science and Engineering,
Huazhong University of Science and Technology\\
\textsuperscript{\rm 2}Sichuan Engineering Technology Research Center for Data Security and Privacy Protection\\
\textsuperscript{\rm 3} College of Computer Science,
Chongqing University\\
\textsuperscript{\rm 4} School of Software Engineering, 
Huazhong University of Science and Technology \\
\textsuperscript{\rm 5} School of Information and Communication Technology, Griffith University \\

\{hyf1009, lluxue, yufei17, zzzjb2005, minghuili, hushengshan\}@hust.edu.cn,
zhouziqi@cqu.edu.cn,\\
leo.zhang@griffith.edu.au
}


\begin{document}

\maketitle
\begin{abstract}
Query-based multi-object tracking (MOT) integrates object detection and trajectory association into a unified framework. Its query propagation mechanism improves temporal modeling but also introduces new robustness risks. MOT processes long videos and therefore requires perturbations that transfer across videos. However, existing attacks lack a unified framework to exploit transferable vulnerabilities in the coupling between perception and propagation. 
To address this gap, we propose AdvMOT, a universal adversarial attack for query-based MOT that generates highly transferable adversarial examples.
AdvMOT first introduces a perception prototype optimization strategy. It aggregates consistent perception information from semantics-preserving augmented frames and constructs a stable prototype as the optimization reference. This strategy reduces dependence on input-specific query states and improves adversarial transferability. AdvMOT then applies a perception degradation attack to jointly disrupt scene context and object appearance features, thereby weakening tracker perception. AdvMOT also introduces a trajectory propagation deviation attack that corrupts the query states maintained by track queries and disrupts cross-frame identity consistency.
Experiments on four query-based trackers and three datasets demonstrate the stable and significant attack effectiveness of AdvMOT. On average, AdvMOT reduces $\mathrm{HOTA}$ and $\mathrm{IDF1}$ by $69.40\%$ and $75.33\%$, respectively. Physical-world validation experiments demonstrate the transferability of AdvMOT. 
\end{abstract}
\section{Introduction}

\textit{Multi-object tracking} (MOT) aims to localize multiple objects in a video and preserve their identities across consecutive frames. Traditional methods~\cite{braso2020learning,zhang2022bytetrack,du2023strongsort} mainly follow the detection-based MOT paradigm, which first detects objects in each frame and then forms trajectories through explicit association algorithms. Query-based MOT~\cite{zeng2022motr} propagates track queries across frames to localize objects and associate trajectories, reduces its reliance on separate association modules, and achieves strong performance on multiple benchmarks. However, its heavy reliance on track queries also introduces new robustness risks. 
Recent work~\cite{bouzidi2026out} first reveals the vulnerabilities of query allocation and query propagation under input-specific conditions. 
Building on this finding, we note that MOT processes long video sequences, which makes frame-by-frame perturbation optimization inefficient. We therefore learn a \textit{universal adversarial perturbation} (UAP)~\cite{zhou2024darksam,zhou2026universal,zhou2025sam2} that can be reused across frames and videos.

\begin{figure}[t]
\centering
\includegraphics[width=\columnwidth]{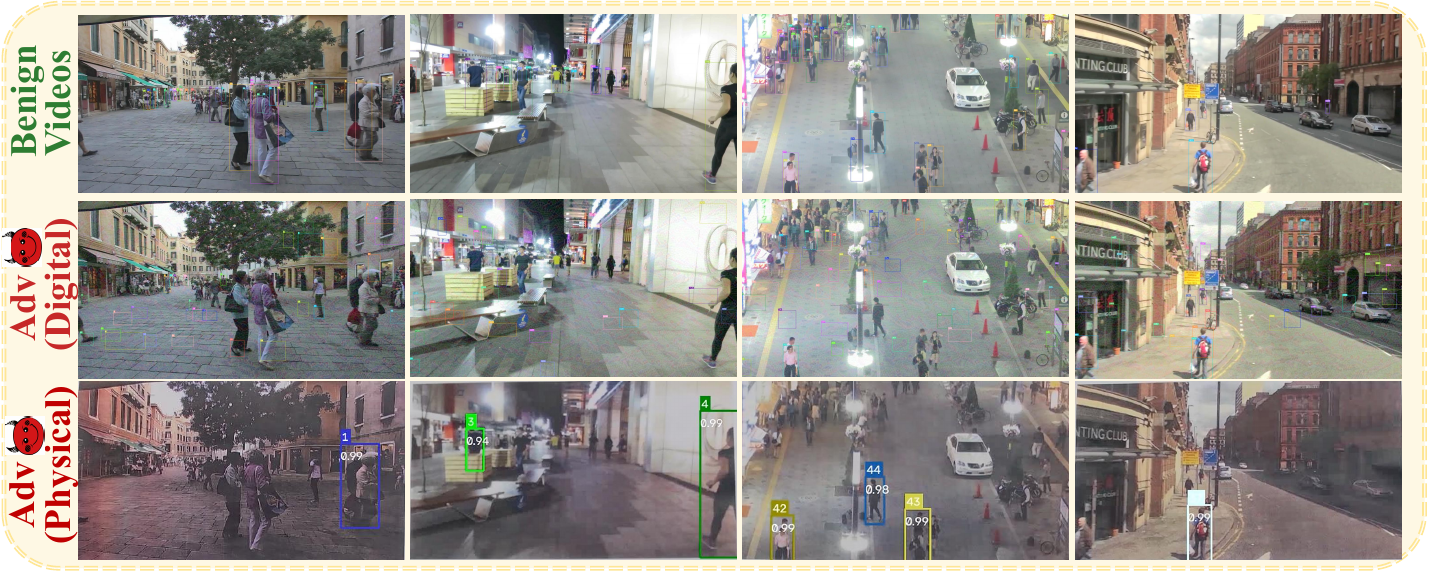}
\caption{Visualization of tracking results. The first row shows the tracking results of benign frames. The second row shows the tracking results of adversarial frames that AdvMOT generates in the digital world. The third row shows the tracking results of adversarial frames that AdvMOT generates in the physical world.}
\label{fig:introduction}
\vspace{-0.2cm}
\end{figure}

\begin{table*}[t]
\centering
\caption{
Comparison of representative adversarial attacks against object detection and multi-object tracking in terms of attack coverage and transferability. MOT-D and MOT-P denote detection-based and query-based MOT trackers, respectively. $\bullet$ denotes support for a property, and $\circ$ denotes no support.
}
\label{tab:attack_comparison}

\scriptsize

\renewcommand{\arraystretch}{0.90}

\setlength{\tabcolsep}{3.5pt}

\setlength{\aboverulesep}{0.8pt}
\setlength{\belowrulesep}{0.8pt}
\setlength{\cmidrulesep}{0.8pt}
\setlength{\cmidrulekern}{2pt}

\resizebox{\linewidth}{!}{
\begin{tabular}{lllccccc}
\toprule

&
&
&
\multicolumn{3}{c}{\textbf{Attack Coverage}}
&
\multicolumn{2}{c}{\textbf{Transferability}}
\\[1pt]

\cmidrule(lr){4-6}
\cmidrule(lr){7-8}
\noalign{\vskip 1pt}

\makecell{\textbf{Attack}\\\textbf{Category}}
&
\makecell{\textbf{Attack}\\\textbf{Method}}
&
\makecell{\textbf{Victim}\\\textbf{Model}}
&
\makecell{\textbf{Object}\\\textbf{Detection}}
&
\makecell{\textbf{Trajectory}\\\textbf{Association}}
&
\makecell{\textbf{Jointly Modeled}\\\textbf{Detection--Association}}
&
\makecell{\textbf{Cross-video}\\\textbf{Ability}}
&
\makecell{\textbf{Physical-world}\\\textbf{Effectiveness}}
\\

\midrule


\multirow{3}{*}{
    \makecell[l]{Object\\Detection}
}
&
Daedalus~\cite{wang2021daedalus}
&
Detector
&
$\bullet$
&
$\circ$
&
$\circ$
&
$\circ$
&
$\circ$
\\

&
NumbOD~\cite{zhou2025numbod}
&
Detector
&
$\bullet$
&
$\circ$
&
$\circ$
&
$\circ$
&
$\circ$
\\

&
UPC~\cite{huang2020universal}
&
Detector
&
$\bullet$
&
$\circ$
&
$\circ$
&
$\circ$
&
$\bullet$
\\

\midrule


\multirow{6}{*}{
    \makecell[l]{Multi-Object\\Tracking}
}
&
Hijacking~\cite{jia2020fooling}
&
MOT-D
&
$\bullet$
&
$\bullet$
&
$\circ$
&
$\circ$
&
$\circ$
\\

&
F\&F~\cite{zhou2023f}
&
MOT-D
&
$\bullet$
&
$\bullet$
&
$\circ$
&
$\circ$
&
$\circ$
\\

&
TAA~\cite{hu2026trajectory}
&
MOT-D
&
$\bullet$
&
$\bullet$
&
$\circ$
&
$\circ$
&
$\circ$
\\

\cmidrule(lr){2-8}

&
$\mathrm{FADE}_{\mathrm{TMC}}$~\cite{bouzidi2026out}
&
MOT-P
&
$\circ$
&
$\bullet$
&
$\circ$
&
$\circ$
&
$\circ$
\\

&
$\mathrm{FADE}_{\mathrm{TQF}}$~\cite{bouzidi2026out}
&
MOT-P
&
$\bullet$
&
$\bullet$
&
$\bullet$
&
$\circ$
&
$\circ$
\\

&
\cellcolor{oursrow}\textbf{AdvMOT}
&
\cellcolor{oursrow}\textbf{MOT-P}
&
\cellcolor{oursrow}$\bullet$
&
\cellcolor{oursrow}$\bullet$
&
\cellcolor{oursrow}$\bullet$
&
\cellcolor{oursrow}$\bullet$
&
\cellcolor{oursrow}$\bullet$
\\

\bottomrule
\end{tabular}
}
\vspace{-0.4cm}
\end{table*}
As shown in Table~\ref{tab:attack_comparison}, existing attacks still fail to effectively disrupt the complete query-based MOT pipeline while maintaining cross-video perturbation transferability. Object detection attacks~\cite{wang2021daedalus,zhou2025numbod} mainly disrupt object localization to mislead object detection. UPC~\cite{huang2020universal} further shows that a shared perturbation transfers across images and remains effective under real-world conditions. However, these methods only disrupt the spatial localization of objects in a single frame and ignore trajectory association in MOT. They therefore cannot fully reveal the temporal robustness of MOT.
In contrast, existing MOT attacks gradually extend the attack surface to the complete tracking process. Hijacking~\cite{jia2020fooling} induces detection box shifts to disrupt Kalman motion prediction and trajectory association, and first reveals the adversarial vulnerability of the complete MOT pipeline. F\&F~\cite{zhou2023f} suppresses true detections and generates false detections to induce incorrect associations, showing that detection errors can propagate to trajectory association. FADE~\cite{bouzidi2026out} injects false queries to occupy the limited query budget and corrupts the propagated query states, revealing robustness risks in query allocation and query propagation in query-based MOT.
Overall, the computational cost of existing MOT attacks increases with video length and the number of videos, while their perturbations cannot transfer across frames and videos. We therefore use a UAP shared across frames and videos to reduce the overall cost of MOT attacks.

However, a UAP alone cannot guarantee effective attacks against query-based MOT. Achieving cross-video transferability while effectively disrupting its temporal mechanisms requires addressing two key challenges. (1) Existing attacks usually optimize for video-specific states, such as motion states or query states. Dynamic query states can cause inconsistent attack objectives and conflicting gradient directions across videos. Therefore, the first challenge in developing universal adversarial attacks for MOT is to reduce cross-video objective inconsistency and gradient conflicts caused by dynamic query states. 
(2) Query-based trackers use visual information from the current frame to perceive targets and track queries to preserve trajectory states, forming an interdependent mechanism for trajectory maintenance. 
Historical query states may still help the tracker recover targets even when the attack disrupts current visual perception. Therefore, the attack must jointly disrupt both visual perception and query propagation.

We propose AdvMOT, a cross-video universal adversarial attack against query-based MOT.
It generates a UAP effective across different frames, videos, datasets, and models. To improve UAP transferability, we first design a perception prototype optimization strategy that aggregates multiple semantics-preserving augmentations of the current frame, extracts consistent semantic information across these augmentations, and constructs a stable optimization reference for the current tracking state. We then propose a perception degradation attack that uses this prototype to enlarge the feature discrepancy between benign and adversarial prototypes at both the global scene and local object levels, thereby weakening the tracker's perception of object locations and appearances as well as its ability to maintain trajectory states. Finally, historical track queries may still help the tracker recover corrupted trajectories, so the trajectory propagation deviation attack further enlarges the discrepancy between benign and adversarial query embeddings and disrupts trajectory state propagation across consecutive frames.

Our main contributions are summarized as follows:
\begin{itemize}
\item 
We propose AdvMOT, a cross-video universal adversarial attack against query-based MOT. It trains only one UAP and applies it to different frames and videos, thereby enabling direct perturbation reuse across long videos.
\item 
We design a perception prototype optimization strategy that aggregates consistent perceptual information across different augmentations of the current frame, provides a stable optimization reference for the UAP, and improves its transferability.
\item 
We conduct extensive experiments on four representative query-based trackers and three benchmark datasets. The results show that AdvMOT transfers consistently across different videos, datasets, and models and outperforms existing attack methods in most settings. Further physical-world experiments verify the effectiveness of AdvMOT under real-world conditions.
\end{itemize}

\section{Related Work}

\subsection{Multi-Object Tracking}
Multi-Object Tracking (MOT) methods generally follow two implementation paradigms: detection-based MOT and query-based MOT. The former first uses a detector to generate frame-level detections and then applies association algorithms to link them into complete trajectories. These trackers achieve stable MOT performance with mature detectors and association algorithms. However, they separate detection from association, which makes their overall performance sensitive to detection errors and association quality. The latter uses track queries to integrate object detection and trajectory association into a unified framework. This design substantially improves temporal modeling. As a result, query-based trackers have been widely applied to real-world scenes such as autonomous driving~\cite{ding2024ada,wang2024onetrack} and medical imaging~\cite{yu2026slice}.
\begin{figure}[t]
\centering
\includegraphics[
    height=0.36\columnwidth,
    keepaspectratio
]{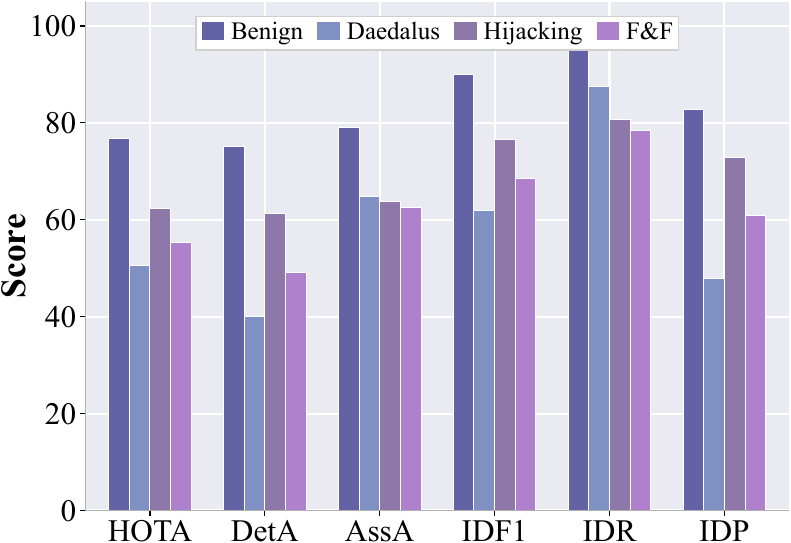}
\hspace{0.02\columnwidth}
\includegraphics[
    height=0.36\columnwidth,
    keepaspectratio
]{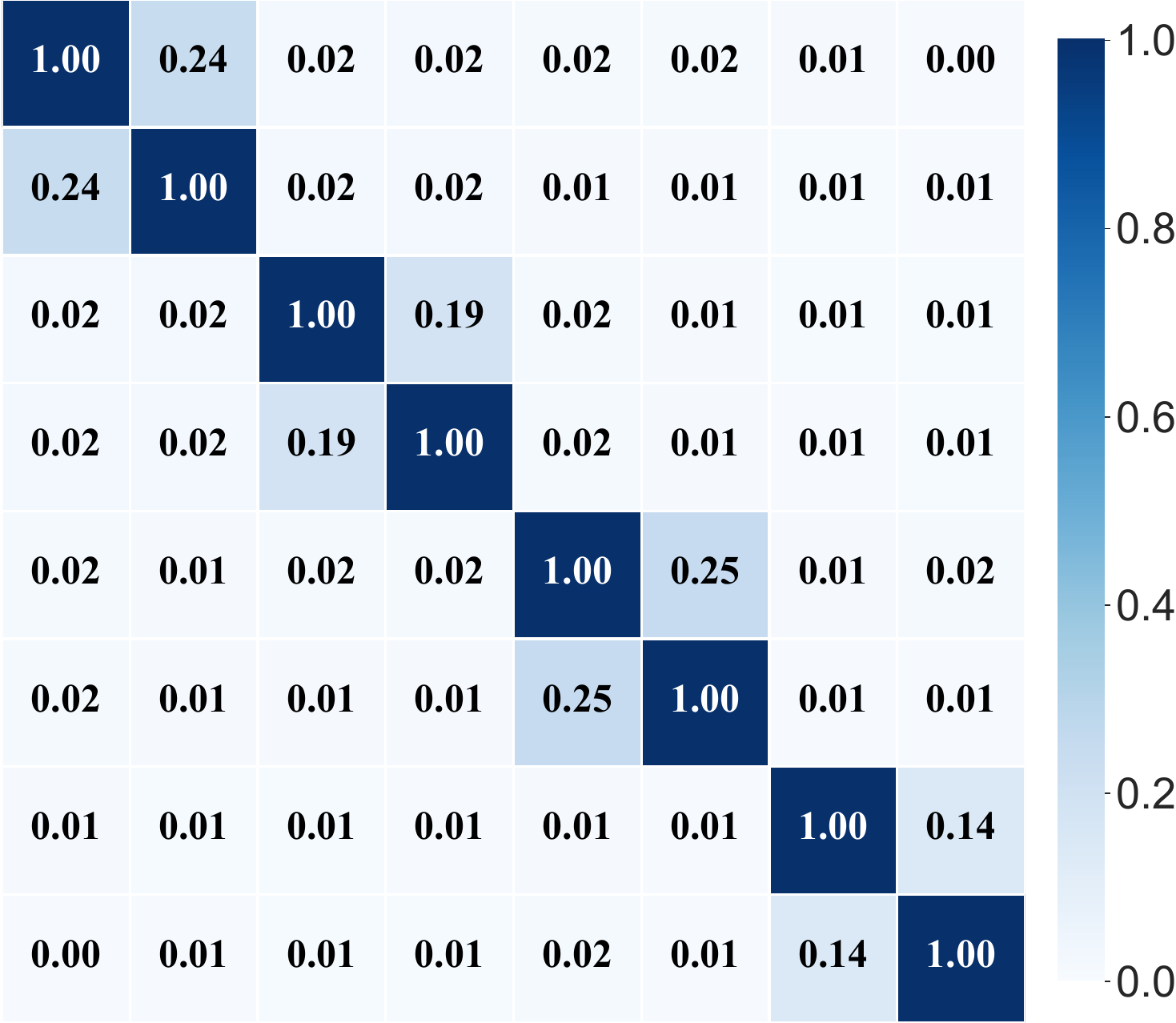}
\par\vspace{-0.3em}
\makebox[0.475\columnwidth][c]{\small (a)}%
\makebox[0.475\columnwidth][c]{\small (b)}
\caption{(a) 
Comparison of existing representative attacks  for  object detection and detection-based MOT. (b) Cosine similarity matrix of perturbation gradients across trajectory states. Rows and columns denote states indexed by video \(V_x\) and frame \(F_y\), and each entry reports the gradient cosine similarity between two states.}
\label{fig:insight1}
\end{figure}
\begin{figure}[t]
\centering
\includegraphics[width=0.95\columnwidth]{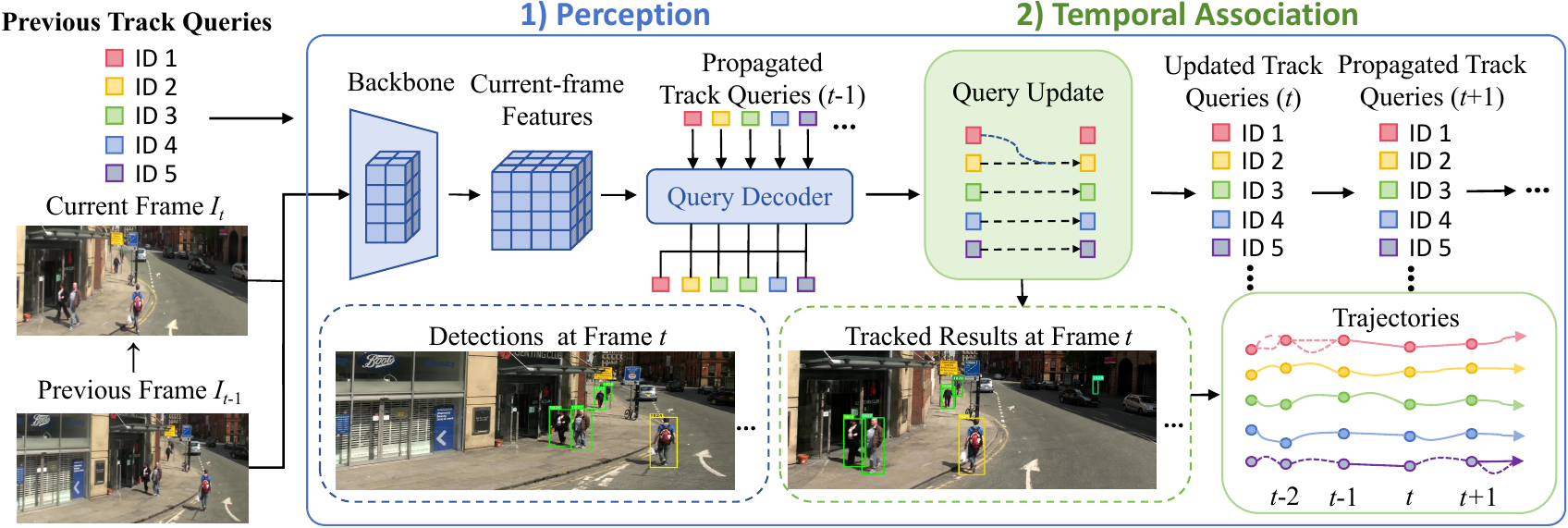}
\caption{Tracking pipeline of query-based MOT.} 
\label{fig:insight2}
\vspace{-0.2cm}
\end{figure}
\subsection{Adversarial Attacks against MOT}

Adversarial attacks~\cite{goodfellow2014explaining,zhou2024securely,advclip,zhou2023downstream,wang2025advedm,wang2025breaking,song2026segtrans,song2025segment,li2024transferable,song2026erosion,yan2026vfacamou,lu2026pretrain,yu2025towards,xia2024transferable,wang2024benchmarking,yu2022towards} add imperceptible perturbations to input images and induce incorrect predictions. Existing studies~\cite{wang2021daedalus,zhou2025numbod} show that object detection models remain vulnerable to adversarial attacks. Patch-based attacks~\cite{huang2020universal,long2024papmot} further extend this threat to the physical world. However, these methods usually focus on object detectors or detection-based MOT, and their static form cannot adapt to complex multi-object temporal dynamics. Therefore, they have limited effectiveness against MOT.
Existing MOT attacks mainly target detection-based MOT and aim to disrupt trajectory association. One class indirectly affects trajectory association by corrupting detection outputs. Prior work~\cite{zhou2023f} generates false detections to induce identity switches and shows that attacking detection outputs alone can effectively disrupt detection-based MOT. Another class~\cite{jia2020fooling,hu2026trajectory} directly manipulates trajectory association. They use motion states or historical trajectory information, respectively, to induce trajectory drift. 
Recent work~\cite{bouzidi2026out} manipulates track queries to amplify attack errors over time and explores the feasibility of simulated physical attacks on query-based MOT. It first reveals persistent error propagation and accumulation risks caused by query propagation. However, it only evaluates attacks in simulation and does not assess their effectiveness in the physical world.

\section{Methodology}

\subsection{Threat Model}
Following~\cite{bouzidi2026out}, we assume that the attacker is able to obtain the query-based tracker $\mathcal{T}(\cdot)$ and can collect publicly available datasets from the Internet to generate adversarial examples. We decompose the tracker into a feature extractor $f(\cdot)$ and a query interaction module $\Phi(\cdot)$.
Furthermore, $\delta$ should be sufficiently small, with its $\ell_p$ norm not exceeding the predefined perturbation magnitude $\epsilon$.
Given an input frame sequence $\mathcal{X}= \{x_i\}_{i=1}^{N}$, we optimize a UAP $\delta$ shared across all frames to generate the adversarial frame sequence $\widetilde{\mathcal{X}}=\{\tilde{x}_i\}_{i=1}^{N}$, where $\tilde{x}_i=x_i+\delta$. The attack aims to maximize the discrepancy $\mathcal{L}$ between the tracker outputs for the
adversarial and benign frame sequences. We formulate this attack as follows:
\begin{equation}
\max_{\delta}\ 
\mathbb{E}_{x_i\sim\mathcal{X}}
\left[
\mathcal{L}\left(
\mathcal{T}(\tilde{x}_i),
\mathcal{T}(x_i)
\right)
\right],
\quad
\text{s.t.}\ 
\|\delta\|_{p}\leq\epsilon
\end{equation}
\subsection{Intuition Behind AdvMOT}

To evaluate whether existing attacks transfer from object detection and detection-based MOT to query-based MOT, we apply them to query-based trackers. We analyze the results from the perspectives of attack design and model architecture to identify the key factors that affect attack performance.

\noindent\textbf{Insight 1: \textit{Reliance on specific trajectory states limits attack transferability.}} 
\refstepcounter{insight}
\label{insight1}
We transfer representative object detection and detection-based MOT attacks to a query-based tracker and evaluate them on MOT17. For a fair comparison, we set the perturbation budget of all attacks to $8/255$. As shown in \Cref{fig:insight1}(a), existing attacks achieve limited overall effectiveness. For example, HOTA remains above $50$ under Daedalus, Hijacking, and F\&F. This result shows that these attacks cannot effectively disrupt trajectory maintenance in query-based MOT.
To investigate the underlying reason, we randomly select four different videos and choose the query states from two adjacent frames in each video. We then analyze the gradient consistency of these query states under state-of-the-art attacks. As shown in \Cref{fig:insight1}(b), the gradient similarity matrix presents a clear block structure. Adjacent frames within the same video have high gradient similarity. In contrast, most off-diagonal regions between different videos show near-zero similarity. This result indicates that existing attack objectives are strongly coupled with video-specific trajectory states, resulting in limited gradient consistency across videos and hindering the learning of transferable perturbations. Therefore, directly transferring existing attacks to query-based MOT cannot achieve stable attack effectiveness. The optimization process requires a reference that captures consistent query information across videos.

\begin{figure*}[!t]
\centering
\includegraphics[width=0.82\textwidth]{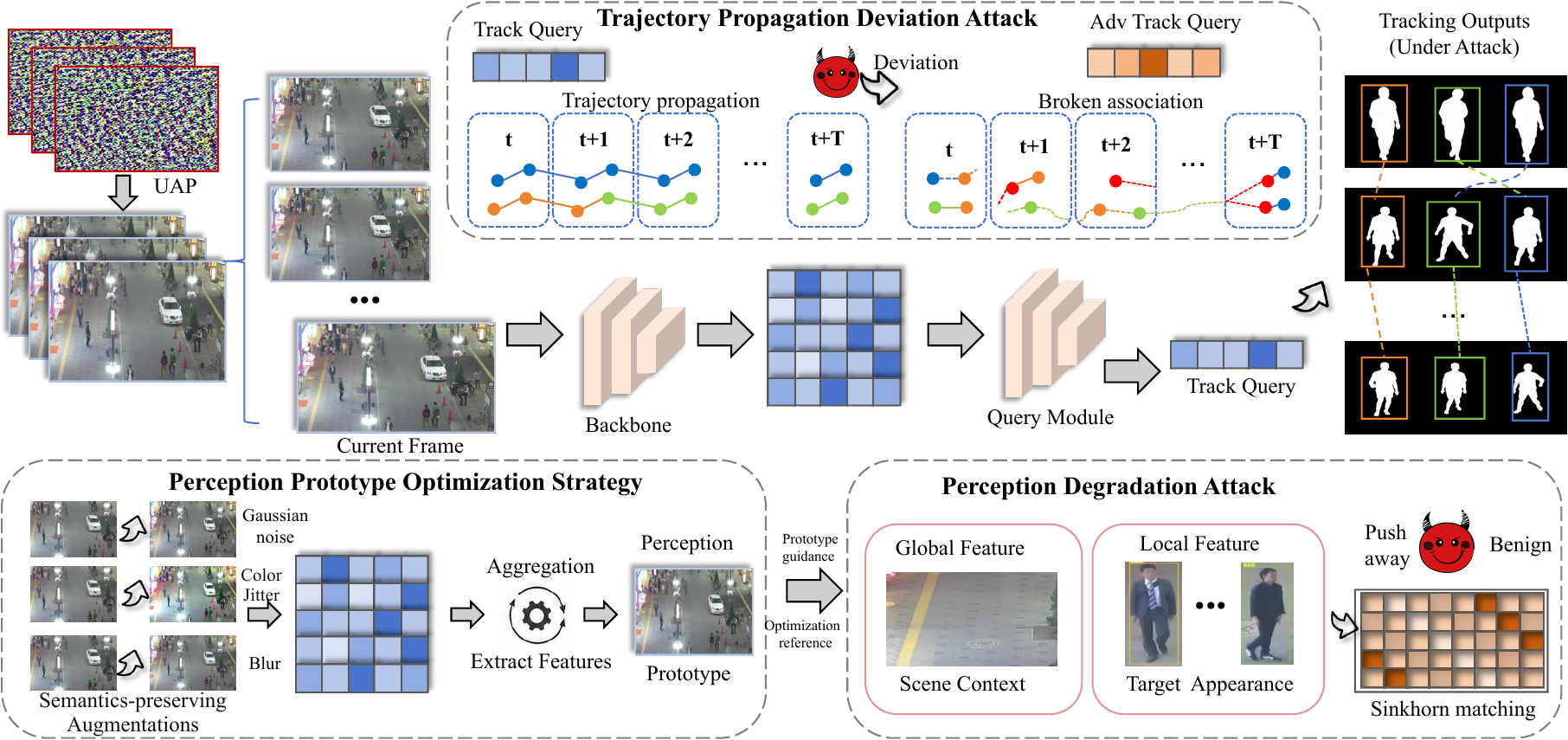}
\caption{Overall framework of AdvMOT.}
\label{fig:framework}
\vspace{-0.2cm}
\end{figure*}


\refstepcounter{insight}
\label{insight2}
\noindent\textbf{Insight \theinsight: \textit{The coupling between visual perception and query propagation weakens attack effectiveness.}}
As shown in \Cref{fig:insight2}, query-based MOT maintains object trajectories through the interaction between current-frame visual perception and cross-frame query propagation. However, existing attacks usually target either current-frame prediction or query propagation. They cannot fully disrupt this trajectory maintenance mechanism. When attacks disrupt visual perception, historical track queries can still maintain or recover object trajectories. When attacks corrupt query states, current-frame visual information can perceive targets again and correct the trajectories. The other process therefore compensates for attacks on either process, which limits attack persistence and effectiveness. Based on this observation, we design a perception degradation attack and a propagation deviation attack to jointly disrupt current-frame target perception and historical trajectory state propagation.
\begin{table*}[t]
\centering
\small
\renewcommand{\arraystretch}{1.25}
\setlength{\tabcolsep}{3.6pt}
\caption{Attack performance of AdvMOT. Gray rows denote benign results, and white rows denote adversarial results. We report all adversarial results as the mean $\pm$ sample standard deviation over three random seeds. For the Average column, we compute the row-wise average for each seed and then report the mean $\pm$ sample standard deviation across the three seed-level averages.}
\resizebox{\textwidth}{!}{
\begin{tabular}{@{} l *{12}{c} @{}}
\toprule
\multirow{2}{*}{Metric}
& \multicolumn{3}{c}{MOTR}
& \multicolumn{2}{c}{MOTRv2}
& \multicolumn{3}{c}{MeMOTR}
& \multicolumn{3}{c}{CO-MOT}
& \multirow{2}{*}{Average} \\
\cmidrule(lr){2-4}
\cmidrule(lr){5-6}
\cmidrule(lr){7-9}
\cmidrule(lr){10-12}
& MOT17 & MOT20 & DanceTrack
& MOT17 & DanceTrack
& MOT17 & MOT20 & DanceTrack
& MOT17 & MOT20 & DanceTrack
& All \\
\midrule
\rowcolor{gray!10}
HOTA$\downarrow$
& 76.83 & 46.67 & 74.94
& 59.56 & 70.00
& 77.77 & 48.52 & 80.45
& 76.86 & 46.54 & 78.18
& 66.94 \\
& $16.39\pm1.08$ & $15.32\pm0.17$ & $20.49\pm0.23$
& $47.95\pm6.39$ & $23.06\pm0.84$
& $28.17\pm0.53$ & $6.65\pm0.31$ & $23.47\pm1.82$
& $21.87\pm0.53$ & $10.78\pm0.27$ & $8.56\pm0.80$
& $20.25\pm0.84$ \\
\rowcolor{gray!10}
DetA$\downarrow$
& 75.05 & 32.82 & 81.36
& 50.19 & 71.75
& 76.11 & 34.85 & 81.43
& 75.02 & 33.81 & 79.15
& 62.87 \\
& $5.12\pm0.67$ & $4.24\pm0.11$ & $17.99\pm0.55$
& $37.10\pm7.17$ & $22.42\pm0.71$
& $12.93\pm0.47$ & $0.71\pm0.06$ & $18.53\pm2.06$
& $8.58\pm0.38$ & $2.17\pm0.12$ & $3.41\pm0.19$
& $12.11\pm0.88$ \\
\rowcolor{gray!10}
AssA$\downarrow$
& 78.99 & 67.21 & 69.08
& 71.21 & 68.32
& 79.72 & 68.35 & 79.50
& 79.09 & 65.14 & 77.24
& 73.08 \\
& $55.10\pm0.88$ & $55.88\pm0.24$ & $24.61\pm0.08$
& $63.06\pm3.90$ & $23.78\pm0.98$
& $61.90\pm0.06$ & $63.02\pm0.53$ & $30.63\pm1.28$
& $57.53\pm0.19$ & $54.83\pm0.35$ & $21.83\pm2.73$
& $46.56\pm0.77$ \\
\rowcolor{gray!10}
IDF1$\downarrow$
& 90.07 & 56.90 & 78.29
& 72.90 & 76.03
& 90.19 & 59.92 & 85.39
& 89.85 & 59.38 & 82.94
& 76.53 \\
& $9.63\pm1.70$ & $9.71\pm0.21$ & $18.50\pm0.46$
& $58.55\pm10.35$ & $30.81\pm0.85$
& $26.77\pm0.75$ & $1.70\pm0.15$ & $25.99\pm2.72$
& $17.39\pm0.90$ & $5.37\pm0.30$ & $6.47\pm0.41$
& $19.17\pm1.23$ \\
\rowcolor{gray!10}
IDR$\downarrow$
& 98.72 & 44.87 & 75.47
& 65.49 & 67.13
& 98.54 & 47.42 & 79.35
& 98.02 & 47.30 & 75.95
& 72.57 \\
& $21.47\pm0.61$ & $5.21\pm0.12$ & $26.03\pm0.29$
& $49.09\pm10.11$ & $19.64\pm0.67$
& $16.09\pm0.57$ & $0.86\pm0.08$ & $16.98\pm1.61$
& $25.38\pm2.01$ & $2.78\pm0.16$ & $3.43\pm0.20$
& $17.00\pm1.23$ \\
\rowcolor{gray!10}
IDP$\downarrow$
& 82.82 & 77.73 & 81.34
& 82.20 & 87.66
& 83.14 & 81.37 & 92.43
& 82.94 & 79.75 & 91.36
& 83.89 \\
& $6.25\pm1.41$ & $71.02\pm0.44$ & $14.36\pm0.63$
& $72.71\pm9.50$ & $71.49\pm0.58$
& $79.65\pm0.63$ & $79.02\pm0.97$ & $55.42\pm7.70$
& $13.28\pm1.14$ & $76.55\pm0.42$ & $56.92\pm8.02$
& $54.24\pm2.17$ \\
\bottomrule
\end{tabular}
}
\label{tab:main_experiment}
\end{table*}
\subsection{AdvMOT: A Complete Illustration}

In this section, we propose AdvMOT, a highly transferable universal adversarial attack for query-based trackers. ~\Cref{fig:framework} illustrates the overall framework of AdvMOT. 
It contains perception prototype optimization, perception degradation attack, and trajectory propagation deviation attack. 
We define the overall optimization objective as follows:
\begin{equation}
\mathcal{J}_{total} = \mathcal{J}_{pd} + \mathcal{J}_{tpd}
\end{equation}
where \(\mathcal{J}_{pd}\) denotes the perception degradation loss. 
\(\mathcal{J}_{tpd}\) denotes the trajectory propagation deviation loss.

\noindent\textbf{Perception Prototype Optimization Strategy.} 
To improve the transferability of the UAP across different videos and scenes, we propose a perception prototype optimization strategy. The strategy applies multiple semantics-preserving data augmentations to construct perception prototypes that represent the tracking state of the current frame. These prototypes provide optimization references for the subsequent perception degradation attack.
For an input frame sequence $\mathcal{X}$ and adversarial sequence $\tilde{\mathcal{X}}$, we apply $K$ augmentations $A_k(\cdot)$ to each pair of corresponding frames.
We then aggregate the augmented frames and feed the results into $f(\cdot)$ to construct the benign perception prototype $p_i$ and the adversarial perception prototype $\tilde{p}_i$.
\begin{equation}
p_i = f\left(\frac{1}{K}\sum_{k=1}^{K} A_k(x_i)\right),
\qquad
\tilde{p}_i = f\left(\frac{1}{K}\sum_{k=1}^{K} A_k(\tilde{x}_i)\right)
\end{equation}
where $K$ denotes the number of data augmentations. 

\noindent\textbf{Perception Degradation Attack.} We use both global and local information from prototype features to disrupt the trajectory perception ability of the tracker. Following optimal transport theory~\cite{villani2009optimal}, we model the token sets extracted from the benign prototype and the adversarial prototype as two discrete empirical distributions. This avoids the limitation of one-to-one matching at fixed spatial positions. We use optimal transport to build a soft matching relation between them.
First, we define the cosine transport cost between the \(m\)-th benign prototype feature token and the \(n\)-th adversarial prototype feature token as follows:
\begin{equation}
C_{mn}
=
Cos\left(
\left(p_i\right)_{m},
\left(\tilde{p}_i\right)_{n}
\right)
\end{equation}
where \(Cos(\cdot)\) denotes the cosine distance. Then, we construct the Sinkhorn kernel~\cite{cuturi2013sinkhorn} from the cost \(C_{mn}\). We solve the optimal transport plan with the Sinkhorn-Knopp scaling algorithm~\cite{jia2026adversarial}:
\begin{equation}
T_{mn}
=
u_m G_{mn} v_n
\end{equation}
where \(G\) denotes the Sinkhorn kernel induced by the transport cost, and \(u\) and \(v\) denote the row and column scaling vectors in the Sinkhorn-Knopp algorithm. The resulting \(T_{mn}\) represents the soft matching weight between the \(m\)-th benign feature and the \(n\)-th adversarial feature. At the global level, we guide the adversarial prototype features away from the benign prototype features. We define the global perception degradation loss as follows:
\begin{equation}
\mathcal{J}_{global}
= \sum\limits_{m,n} T_{mn}^{g}\!C_{mn}^{g}
\end{equation}
where superscript \(g\) denotes global features. Furthermore, we select target boxes with valid track IDs and high classification confidence for local perception degradation. We crop the corresponding local target features from the benign prototype features and the adversarial prototype features. We define the local perception degradation loss as follows:
\begin{equation}
\mathcal{J}_{local}
= \frac{1}{R}\sum_{r=1}^{R}\sum\limits_{m,n} T_{mn}^{l,r}\!C_{mn}^{l,r}
\end{equation}
where \(R\) denotes the number of selected local targets, and superscript \(l\) denotes local features. Finally, we define the optimization objective of the perception degradation attack as follows:
\begin{equation}
\mathcal{J}_{pd} =  \mathcal{J}_{global} + \alpha \mathcal{J}_{local}
\end{equation}

\noindent\textbf{Trajectory Propagation Deviation Attack.} Insight~\ref{insight2} motivates us to propose a trajectory propagation deviation attack that disrupts the query propagation mechanism.
Let \(q_{i-1}\) denote the track query propagated from the previous frame. The track query \(q_i\) in the \(i\)-th frame is formulated as follows:
\begin{equation}
q_i=\Phi\left(x_i,q_{i-1}\right)
\end{equation}
Correspondingly, we denote the benign query and the adversarial query as \(q_i\) and \(\tilde{q}_i\), respectively. We define the trajectory propagation deviation loss to disrupt the trajectory query state in the adversarial frame as follows:
\begin{equation}
\mathcal{J}_{tpd}
=
\ell_{\mathrm{MSE}}
\left(
q_i,
\tilde{q}_i
\right)
\end{equation}
where $\ell_{\mathrm{MSE}}$ is the mean squared error loss. 
Finally, AdvMOT jointly maximizes the perception degradation loss and the trajectory propagation deviation loss. 

\begin{table*}[t]
  \centering
  \scriptsize
  \renewcommand{\arraystretch}{1.05}
  \setlength{\tabcolsep}{2pt}
    \caption{Comparison with Existing Attacks on MOT17. $\mathcal{M}_{1}$, $\mathcal{M}_{2}$, $\mathcal{M}_{3}$, and $\mathcal{M}_{4}$ denote MOTR, MOTRv2, MeMOTR, and CO-MOT, respectively.}
  \resizebox{\textwidth}{!}{
  \begin{tabular}{l *{24}{c}}
    \toprule
    Metric
    & \multicolumn{4}{c}{Daedalus}
    & \multicolumn{4}{c}{Hijacking}
    & \multicolumn{4}{c}{F\&F}
    & \multicolumn{4}{c}{$\mathrm{FADE}_{\mathrm{TMC}}$}
    & \multicolumn{4}{c}{$\mathrm{FADE}_{\mathrm{TQF}}$}
    & \multicolumn{4}{c}{\textbf{Ours}} \\
    \cmidrule(lr){2-5}
    \cmidrule(lr){6-9}
    \cmidrule(lr){10-13}
    \cmidrule(lr){14-17}
    \cmidrule(lr){18-21}
    \cmidrule(lr){22-25}
    & $\mathcal{M}_{1}$ & $\mathcal{M}_{2}$ & $\mathcal{M}_{3}$ & $\mathcal{M}_{4}$
    & $\mathcal{M}_{1}$ & $\mathcal{M}_{2}$ & $\mathcal{M}_{3}$ & $\mathcal{M}_{4}$
    & $\mathcal{M}_{1}$ & $\mathcal{M}_{2}$ & $\mathcal{M}_{3}$ & $\mathcal{M}_{4}$
    & $\mathcal{M}_{1}$ & $\mathcal{M}_{2}$ & $\mathcal{M}_{3}$ & $\mathcal{M}_{4}$
    & $\mathcal{M}_{1}$ & $\mathcal{M}_{2}$ & $\mathcal{M}_{3}$ & $\mathcal{M}_{4}$
    & $\mathcal{M}_{1}$ & $\mathcal{M}_{2}$ & $\mathcal{M}_{3}$ & $\mathcal{M}_{4}$ \\
    \midrule

    HOTA$\downarrow$
    & 50.16 & 60.30 & 68.21 & 56.81
    & 60.94 & 59.56 & 77.82 & 63.38
    & 55.22 & 58.70 & 67.18 & 58.16
    & 41.18 & 50.88 & 49.11 & 48.60
    & 57.71 & 59.66 & 70.73 & 69.22
    & \textbf{17.60} & \textbf{40.57} & \textbf{27.64} & \textbf{21.46} \\

    DetA$\downarrow$
    & 39.65 & 51.71 & 64.94 & 50.46
    & 60.14 & 50.78 & 76.14 & 59.86
    & 49.36 & 49.28 & 63.18 & 53.10
    & 40.38 & 39.06 & 41.97 & 41.58
    & 50.65 & 50.83 & 68.05 & 66.04
    & \textbf{5.84} & \textbf{28.82} & \textbf{12.48} & \textbf{8.29} \\

    AssA$\downarrow$
    & 64.20 & 70.82 & 72.31 & 64.46
    & 62.17 & 70.34 & 79.79 & 67.61
    & 62.19 & 70.46 & 72.03 & 64.10
    & \textbf{42.37} & 66.70 & \textbf{58.19} & 57.33
    & 66.29 & 70.52 & 74.05 & 73.00
    & 55.28 & \textbf{58.55} & 61.83 & \textbf{57.32} \\

    IDF1$\downarrow$
    & 61.36 & 74.55 & 87.34 & 72.60
    & 75.12 & 73.61 & 90.21 & 83.33
    & 68.69 & 72.17 & 84.93 & 75.81
    & 49.58 & 61.41 & 67.54 & 66.14
    & 72.48 & 73.75 & 88.44 & 86.39
    & \textbf{11.57} & \textbf{46.60} & \textbf{26.13} & \textbf{16.42} \\

    IDR$\downarrow$
    & 87.18 & 68.07 & 96.98 & 72.67
    & 78.63 & 66.65 & 98.63 & 86.52
    & 78.43 & 64.40 & 91.32 & 71.95
    & 43.27 & 49.42 & 59.10 & 56.74
    & 87.69 & 66.87 & 96.82 & 93.76
    & \textbf{22.01} & \textbf{37.42} & \textbf{15.61} & \textbf{24.23} \\

    IDP$\downarrow$
    & 47.34 & 82.39 & 79.45 & 72.53
    & 71.90 & 82.19 & 83.12 & 80.36
    & 61.11 & 82.06 & 79.38 & 80.11
    & 58.05 & 81.08 & \textbf{78.79} & 79.26
    & 61.76 & 82.20 & 81.39 & 80.10
    & \textbf{7.85} & \textbf{61.74} & 80.30 & \textbf{12.42} \\

    \bottomrule
  \end{tabular}}

  \label{tab:comparison_mot17}
\end{table*}

\section{Experiments}
\subsection{Experimental Setting}
\noindent\textbf{Datasets and Models.} We conduct  experiments on MOT17~\cite{dendorfer2021motchallenge}, MOT20~\cite{dendorfer2020mot20}, and DanceTrack~\cite{sun2022dancetrack} datasets. These datasets serve as widely used benchmarks for MOT. We select MOTR~\cite{zeng2022motr}, MOTRv2~\cite{zhang2023motrv2}, MeMOTR~\cite{gao2023memotr}, and CO-MOT~\cite{luo2025co} as representative query-based trackers for evaluation.

\noindent\textbf{Evaluation Metrics.} 
Following~\cite{bouzidi2026out}, we evaluate tracking performance using HOTA, DetA, AssA, IDF1, IDR, IDP, and \textit{attack success rate} (ASR). HOTA measures detection and association quality, whereas IDF1 measures identity consistency. We therefore use HOTA and IDF1 as the primary metrics and provide definitions and formulas for all metrics in Section B of the supplementary material.

\noindent\textbf{Implementation Details.}
We set the upper bound of the perturbation of the universal adversarial attack AdvMOT to $10/255$ and the batch size to 1, and train for 10 epochs using seed 30 unless otherwise specified.
\begin{figure*}[!t]
    \centering
    \setlength{\abovecaptionskip}{10pt}
    \setlength{\belowcaptionskip}{-6pt}

    \begin{subfigure}[t]{0.23\textwidth}
        \centering
        \includegraphics[width=\linewidth]{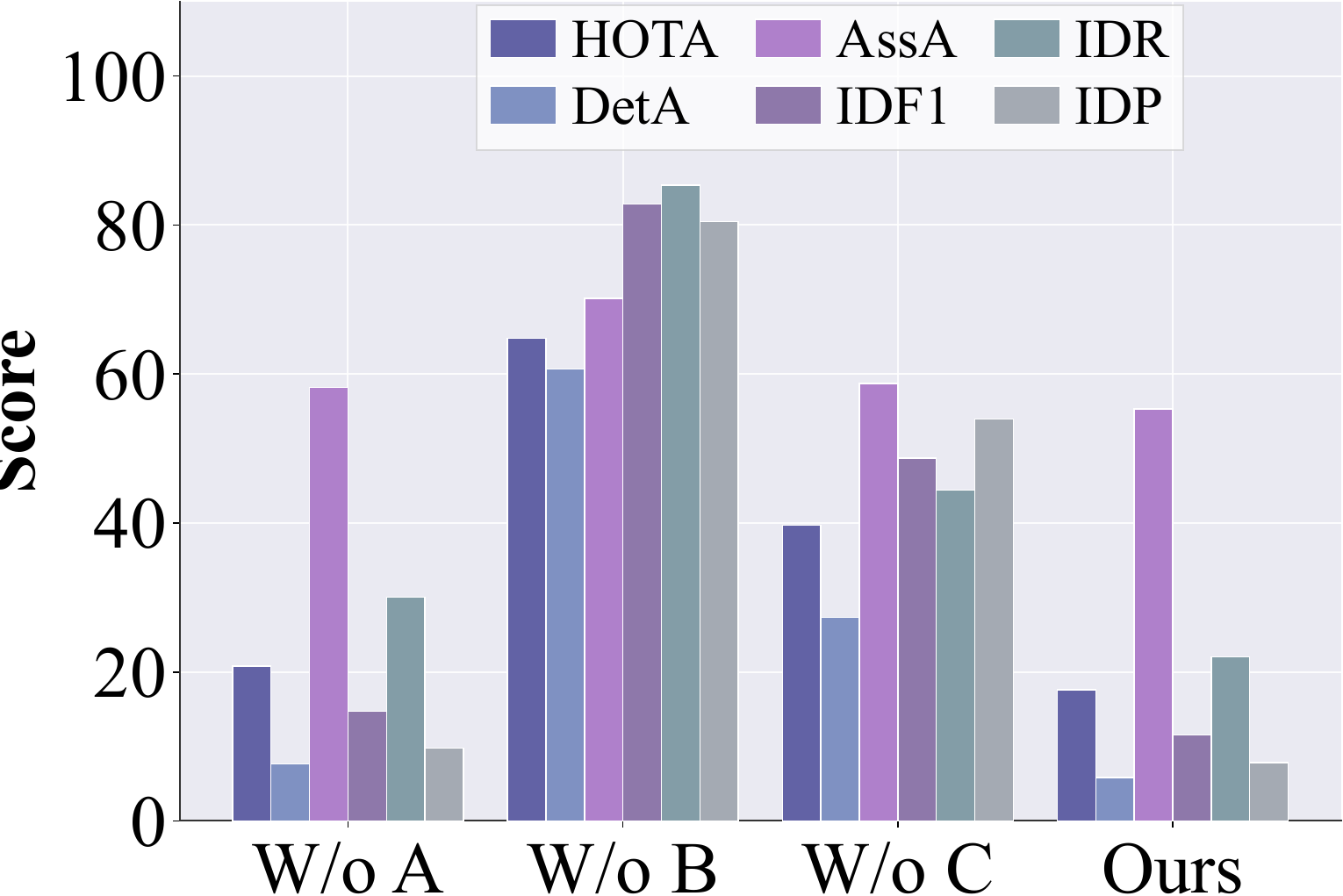}
        \caption{Module}
    \end{subfigure}
    \hfill
    \begin{subfigure}[t]{0.23\textwidth}
        \centering
        \includegraphics[width=\linewidth]{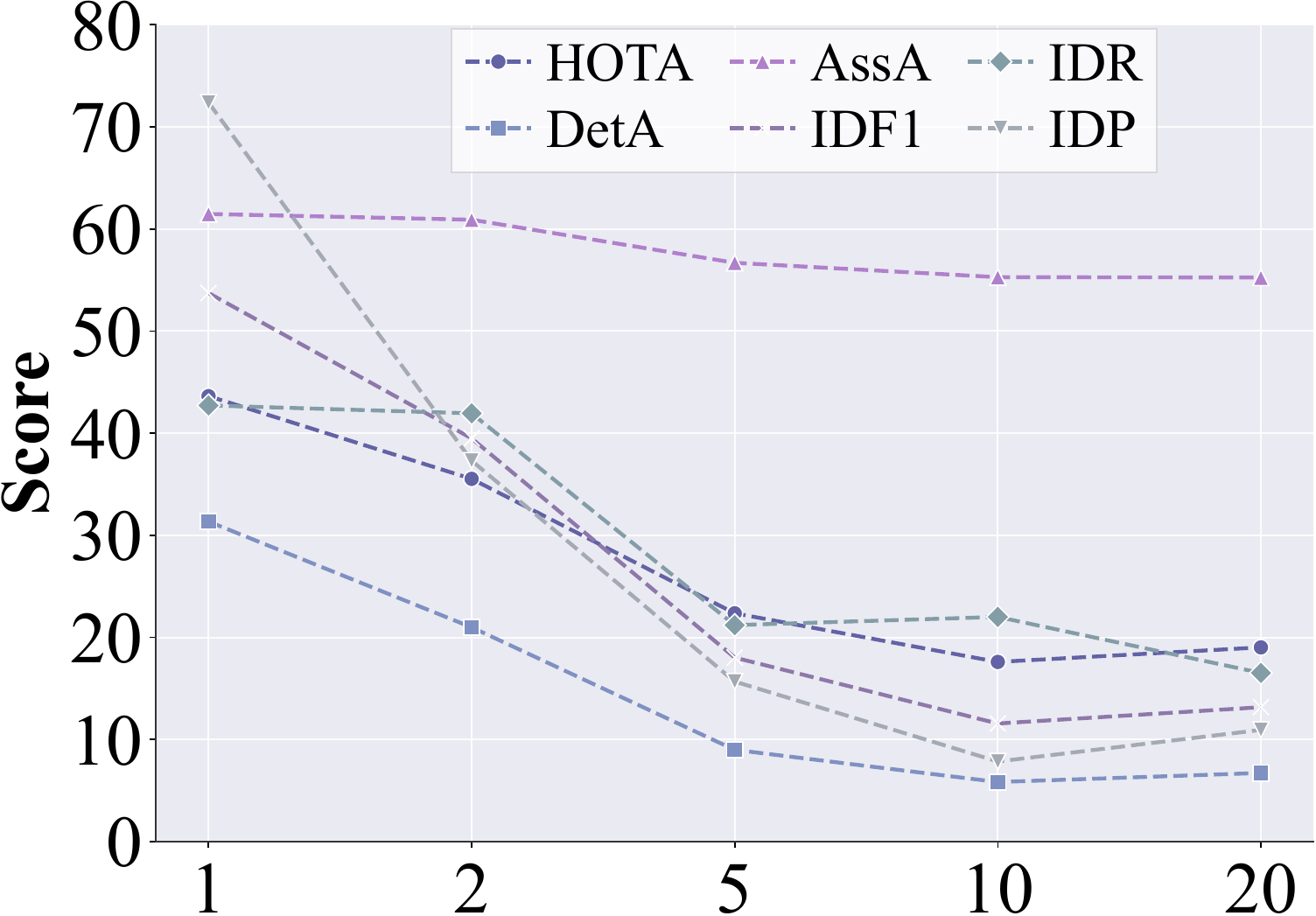}
        \caption{Epoch}
    \end{subfigure}
    \hfill
    \begin{subfigure}[t]{0.23\textwidth}
        \centering
        \includegraphics[width=\linewidth]{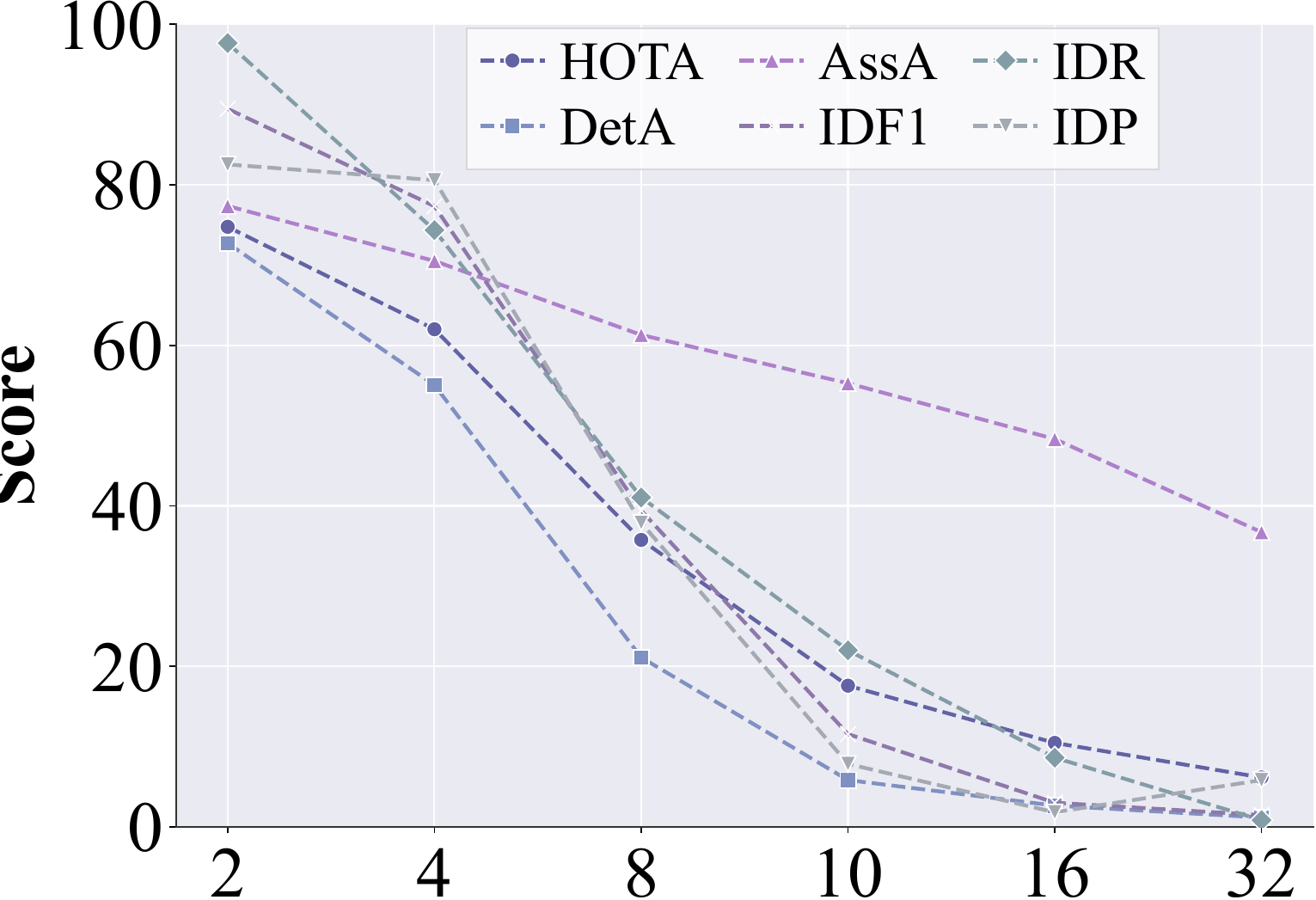}
        \caption{Epsilon}
    \end{subfigure}
    \hfill
    \begin{subfigure}[t]{0.23\textwidth}
        \centering
        \includegraphics[width=\linewidth]{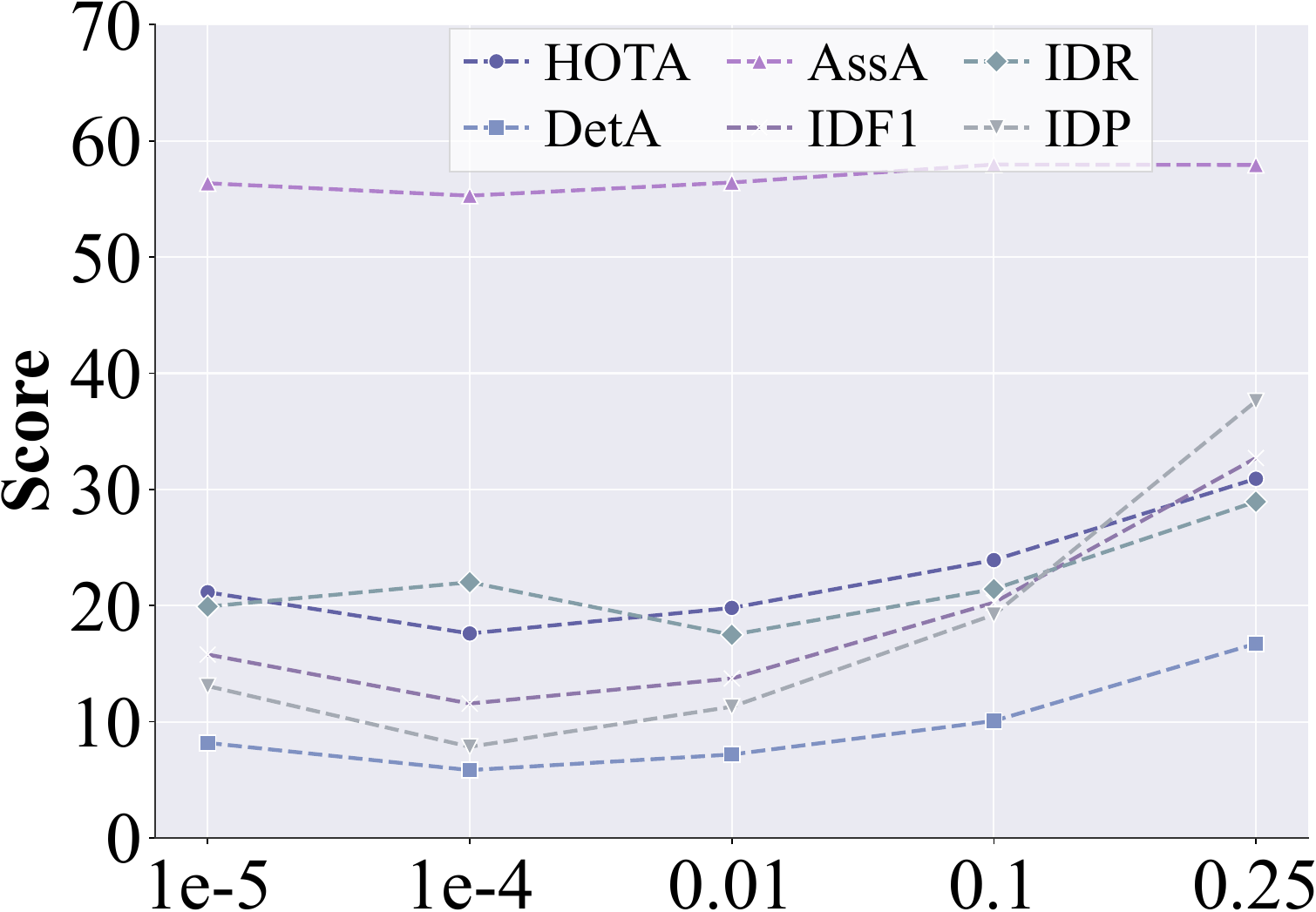}
        \caption{Weight $\alpha$}
    \end{subfigure}
    \vspace{5pt}

    \caption{Ablation results on the effect of different factors on the attack performance of AdvMOT.}
    \label{fig:ablation}
\end{figure*}
\subsection{Attack Performance}

In this section, we evaluate the attack performance of \mbox{AdvMOT} on four representative query-based trackers and three widely used MOT datasets. Table~\ref{tab:main_experiment} reports the quantitative results. 
Across all settings, HOTA and IDF1 decrease by an average of $69.40\%$ and $75.33\%$, respectively. These declines show that our method substantially degrades overall tracking performance and identity association. DetA, IDR, and IDP also decrease by an average of $80.82\%$, $77.46\%$, and $35.11\%$, respectively. These results show that the generated perturbations jointly degrade detection quality, identity recall, and identity matching precision. Notably, HOTA decreases by $89.05\%$ for CO-MOT on DanceTrack. This result shows that the attack severely disrupts overall tracking performance based on detection and association. IDR decreases by $83.67\%$ for MeMOTR on MOT17. This decline shows that the attack greatly weakens the ability of the tracker to identify and maintain target identities. The consistent performance drops across different models and datasets demonstrate the effectiveness of the attack and the stable transferability of the generated perturbations across tracker architectures.

\subsection{Ablation Study}
In this section, we conduct a comprehensive ablation study to examine the contributions of four key factors to the attack performance of AdvMOT. 
All experiments are conducted on MOT17, with MOTR serving as the victim model.

\noindent\textbf{The effect of the module.}
We analyze the contribution of each component in AdvMOT to the overall attack performance. 
Specifically, we remove each module in turn and evaluate its individual effect. 
For simplicity, we use $A$, $B$, and $C$ to represent the perception prototype optimization strategy, the perception degradation attack, and the trajectory propagation deviation attack, respectively. 
The results in ~\Cref{fig:ablation}(a) show that removing any single module significantly reduces the attack effectiveness compared with the complete AdvMOT.

\noindent\textbf{The effect of training epochs.}
We investigate the effect of the number of training epochs on the performance of AdvMOT.
The number of training epochs ranges from $1$ to $20$.
As shown in ~\Cref{fig:ablation}(b), the attack performance improves rapidly during the early stages of training and gradually stabilizes after $5$ epochs, reaching its best performance at $10$ epochs.
Therefore, we set the number of training epochs to $10$ as the default training setting.

\noindent\textbf{The effect of $\epsilon$.}
We evaluate AdvMOT under different perturbation budgets. The perturbation budget ranges from $2/255$ to $32/255$. As shown in ~\Cref{fig:ablation}(c), a larger $\epsilon$ usually produces stronger attack performance. Even with a small budget of $8/255$, AdvMOT still significantly reduces IDF1 by $56.24\%$. This demonstrates the effectiveness of our method under limited perturbations.
\begin{figure*}[!t]
\centering
\includegraphics[width=1\textwidth]{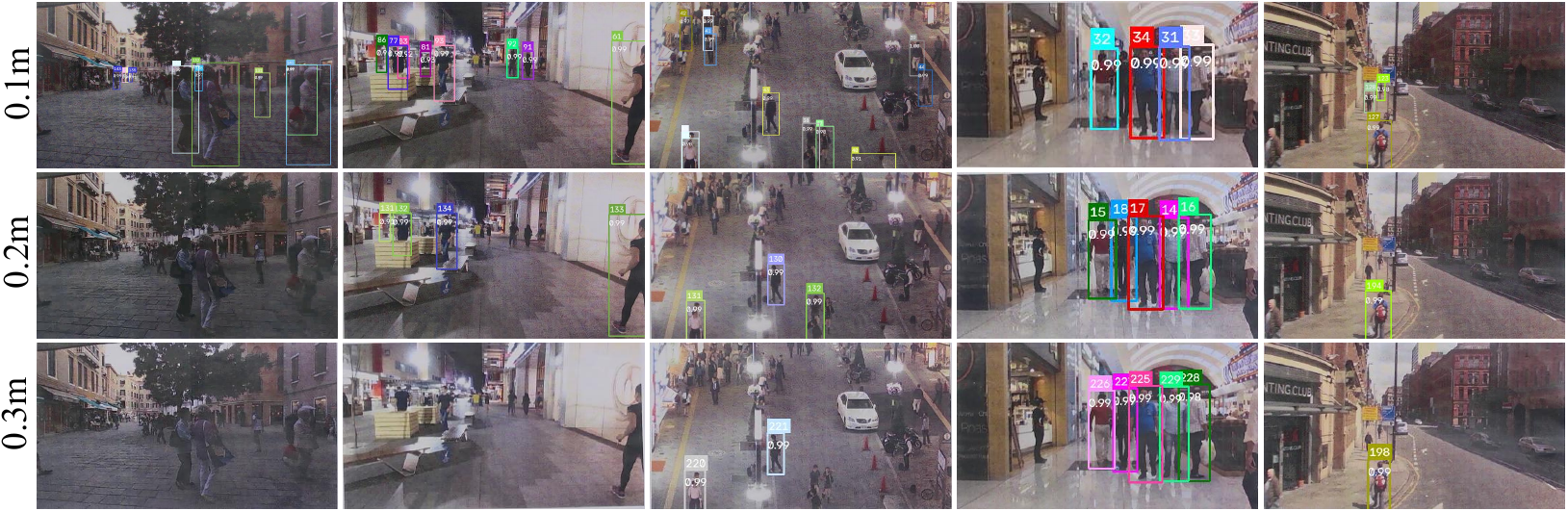}
\caption{Visualization of physical evaluation results under real camera capture at different distances.}
\label{fig:physical-distance}
\end{figure*}

\noindent\textbf{The effect of hyperparameter $\alpha$.} 
We study the effect of the weight \(\alpha\) assigned to the local perception degradation attack. Its value ranges from $1 \times 10^{-5}$ to $2.5 \times 10^{-1}$. As shown in ~\Cref{fig:ablation}(d), the attack performance improves as the weight increases and reaches its peak at $1 \times 10^{-4}$. Further increasing the weight generally weakens the attack effectiveness. Based on these results, we set the default value to $1 \times 10^{-4}$.



\subsection{Comparison Study}

In this section, we compare AdvMOT with representative adversarial attack methods, including Daedalus~\cite{wang2021daedalus}, Hijacking~\cite{jia2020fooling}, F\&F~\cite{zhou2023f}, FADE$_{\mathrm{TMC}}$~\cite{bouzidi2026out}, and FADE$_{\mathrm{TQF}}$~\cite{bouzidi2026out}. To ensure a fair comparison, we uniformly set the perturbation budget to $10/255$ for all methods. Table~\ref{tab:comparison_mot17} reports the quantitative results on MOT17. 
Across all trackers, AdvMOT achieves the lowest HOTA, DetA, IDF1, and IDR scores, demonstrating the strongest attack effectiveness. On average, AdvMOT reduces HOTA and IDF1 to $26.82$ and $25.18$, respectively, while the second-best FADE$_{\mathrm{TMC}}$ achieves 47.44 and 61.17. On MOTR, AdvMOT reduces HOTA and IDF1 to $17.60$ and $11.57$, respectively, compared with 41.18 and 49.58 for FADE$_{\mathrm{TMC}}$. On MeMOTR, AdvMOT reduces DetA and IDR to 12.48 and 15.61, respectively, while FADE$_{\mathrm{TMC}}$ achieves the second-best results of 41.97 and 59.10. These results show that AdvMOT more effectively degrades overall tracking performance across different query-based tracker architectures. We also report comparisons on MOT20 and DanceTrack in Section C.
\subsection{Transferability Study}
As shown in Figure 7, we first evaluate the cross-model transferability of AdvMOT. In Figure 7(a) and Figure 7(b), the vertical axis denotes the surrogate model used to optimize the UAP, and the horizontal axis denotes the victim model used for evaluation. A UAP optimized on MOTR reduces the HOTA and IDF1 of CO-MOT to 18.69 and 13.83, respectively. This result demonstrates effective cross-model transferability.
In Section D, we further evaluate the cross-dataset transferability of AdvMOT. The vertical axis denotes the source dataset used to optimize the UAP, and the horizontal axis denotes the target dataset used for evaluation. A UAP optimized on MOT17 reduces HOTA and IDF1 on MOT20 to 22.64 and 17.99, respectively. This result shows that AdvMOT maintains strong attack performance across different data distributions.
\begin{figure}[t]
    \centering
    \captionsetup[subfigure]{skip=1pt}

    \begin{subfigure}[t]{0.48\columnwidth}
        \centering
        \includegraphics[width=\linewidth]
        {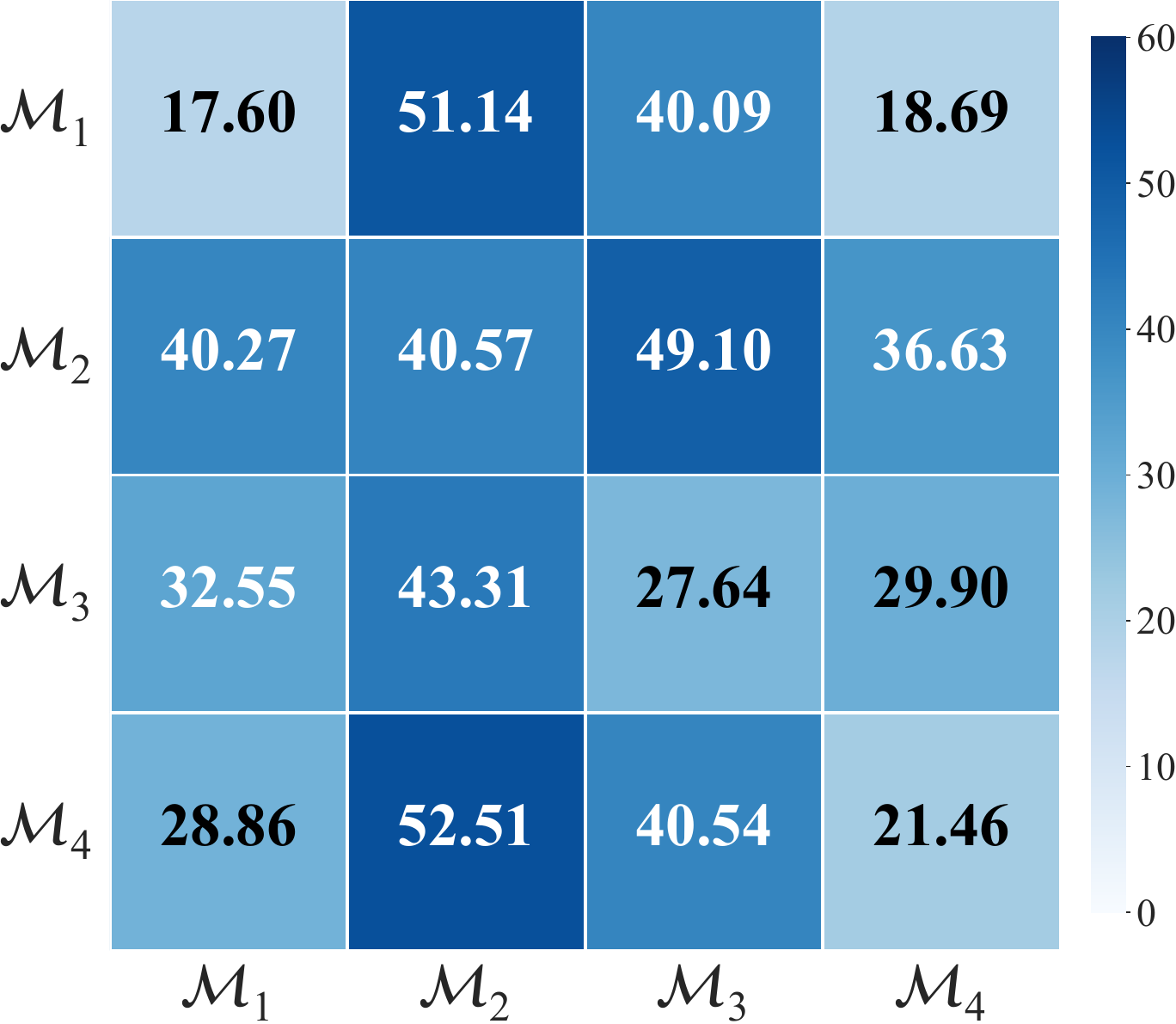}
        \caption{Model HOTA}
        \label{fig:trans-model-hota}
    \end{subfigure}
    \hfill
    \begin{subfigure}[t]{0.48\columnwidth}
        \centering
        \includegraphics[width=\linewidth]
        {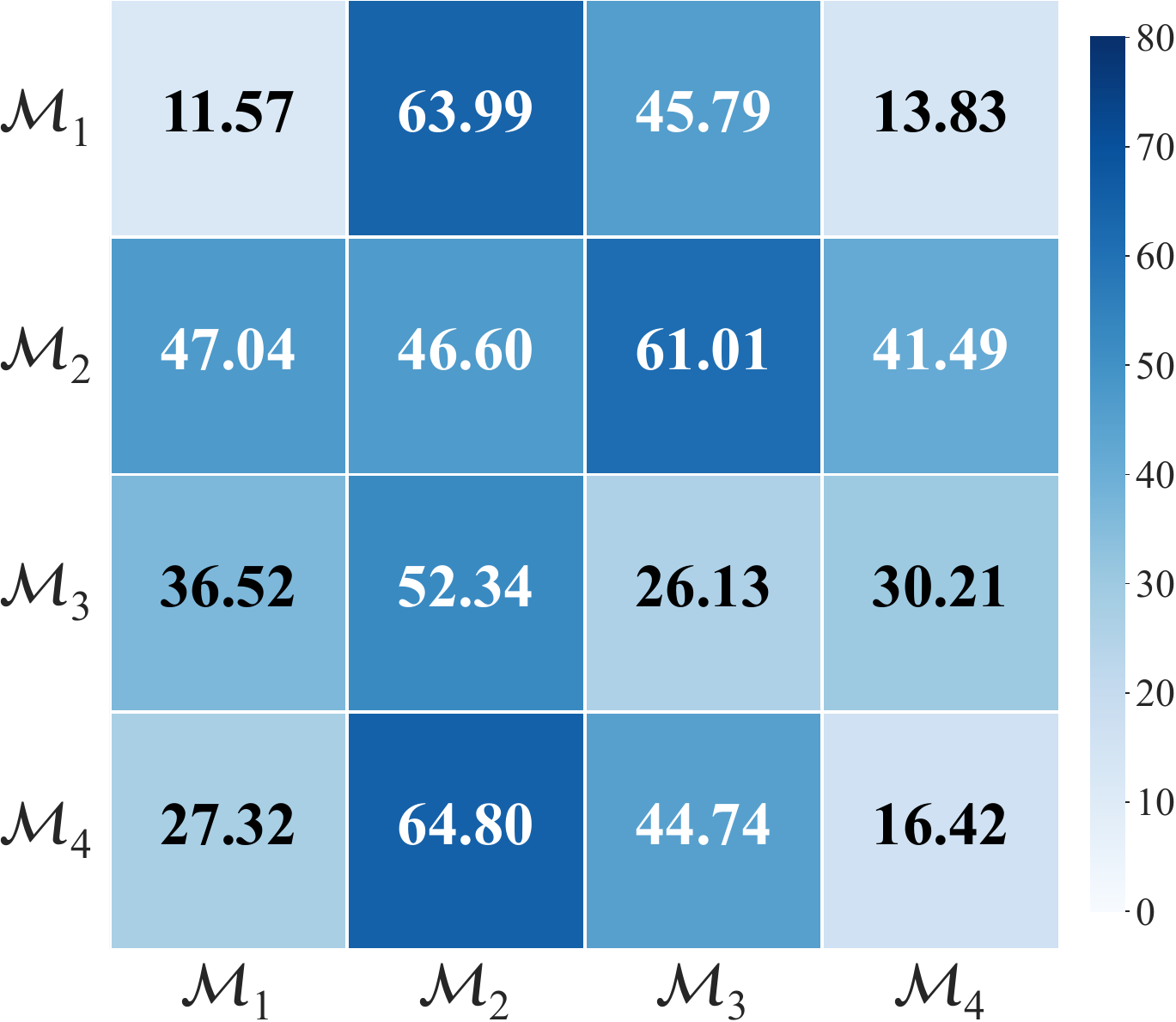}
        \caption{Model IDF1}
        \label{fig:trans-model-idf1}
    \end{subfigure}

    \captionsetup{skip=2pt}
    \caption{Transferability study results. (a) Cross-model attack transfer results on HOTA; and (b) IDF1.}
    \label{fig:trans-model}

    \vspace{-0.2cm}
\end{figure}
\subsection{Physical-World Evaluation}
In this section, we evaluate AdvMOT in the physical world. Physical factors such as lighting and camera distance alter the spatial structure and strength of adversarial perturbations during printing and recapture, which makes physical attacks more challenging. Specifically, we print the adversarial examples optimized in the digital domain on physical media and recapture the corresponding video sequences with a real camera. We then feed the captured videos into query-based trackers and calculate the ASR for different videos and frames. Table 6 in the supplementary material reports the quantitative results. We set the perturbation budget to $16/255$ to further evaluate the effect of camera distance on the physical attack performance of AdvMOT. \Cref{fig:physical-distance} shows the attack results of AdvMOT at different camera distances.

\section{Defense}
In this section, we evaluate the robustness of AdvMOT against common defense strategies applied to query-based trackers on MOT17, including \textit{data preprocessing}~\cite{prakash2018deflecting,zhou2024darksam} and \textit{model pruning}~\cite{zhu2017prune,jordao2021effect}.
\subsection{Data Preprocessing}
We apply Spatter (Sp) and Saturate (Sa) corruptions with severity levels from $1$ to $5$. As shown in Figure 9(a) and Figure 9(b) in Section E, the HOTA and IDF1 of benign videos decrease from above 70 to below 52 as the corruption severity increases. In contrast, both metrics remain below 10 for adversarial videos. These results show that AdvMOT remains effective under strong pre-processing defenses.
\subsection{Model Pruning}
We also evaluate AdvMOT against MOTR and CO-MOT on MOT17 under different pruning ratios. As shown in Figure 9(c) and Figure 9(d), the HOTA and IDF1 of benign videos sharply decrease from above 75 to below 50 as the pruning ratio increases from 0.1 to 0.6. In contrast, both metrics remain below 24 for adversarial videos. These results show that model pruning provides limited defense against AdvMOT.
\section{Conclusions, Limitations, and Broader Impact}
We present AdvMOT, a universal adversarial attack for query-based MOT. AdvMOT targets cross-video transferability and jointly disrupts the coupling between target perception and trajectory propagation. It generates a highly transferable UAP that generalizes across videos and frames.
AdvMOT combines perception prototype optimization, perception degradation, and trajectory propagation deviation. These components improve attack transferability and disrupt target perception and track query propagation. Experiments on four models and three datasets demonstrate strong attack effectiveness. 
Physical-world experiments further validate its transferability and reveal critical robustness risks in query-based MOT.
However, AdvMOT optimizes a global universal perturbation, which limits its practical deployment in real-world scenes. 
Future work will explore local adversarial patches that are more flexible and easier to fabricate and deploy, improving practical deployability.

 \section*{Acknowledgements} 
This work was supported by the National Natural Science Foundation of China under Grant No. 62372196.
This work was also supported by the Open Fund of Sichuan Engineering Technology Research Center for Data Security and Privacy Protection (Grant No. SCDSPP-2026-4).




\bibliography{main}

\end{document}